\documentclass[journal]{IEEEtran} 

\usepackage{xurl}
\usepackage{balance}
\usepackage{amsmath}
\usepackage{amssymb,bm}
\usepackage{amsfonts}
\usepackage{fancyvrb}
\usepackage{enumerate}
\usepackage{tabulary}
\usepackage{multirow}
\usepackage{cite}
\usepackage{graphicx}
\usepackage{epstopdf}
\usepackage[misc]{ifsym}
\usepackage{color}
\usepackage{xcolor}
\usepackage{xxcolor}
\usepackage{pgf}
\usepackage{pgfplots}
\usepgfplotslibrary{statistics}
\usepgfplotslibrary{patchplots}
\usepackage{tikz}
\usepackage{circuitikz}
\usepackage{float}
\usepackage{booktabs}
\usepackage{verbatim}
\usepackage{hyperref}
\usepackage{makecell}
\usepackage{xfrac}
\usepackage{siunitx}
\usepackage{colortbl}
\usepackage{forest}
\usepackage{supertabular}
\usepackage{makecell}
\usepackage[normalem]{ulem}

\tikzstyle{block} = [rectangle, rounded corners, minimum width=2.5cm, minimum height=1cm,text centered, draw=black, fill=blue!20]
\tikzstyle{sensor} = [rectangle, rounded corners, minimum width=2.5cm, minimum height=1cm, text centered, draw=black, fill=green!20]
\tikzstyle{processor} = [rectangle, rounded corners, minimum width=2.5cm, minimum height=1cm, text centered, draw=black, fill=orange!20]
\tikzstyle{arrow} = [thick,->,>=stealth]

\usepackage{pifont}%

\usepackage{subcaption}

\usepgfplotslibrary{groupplots,fillbetween}
\usepackage{pgfplotstable}

\usepackage{ifthen}
\usepackage{forloop}
\usepackage{listings}
\usepackage[lined,boxed,commentsnumbered,linesnumbered]{algorithm2e}

\renewcommand{\arraystretch}{1.5}

\SetAlCapSkip{0.5em}

\begin{document}
\title{\LARGE \bf
Monocular Autonomous Drone Racing From Lab to Field: \\ Lessons From the A2RL~$\times$~DCL 2025 Championship
}

\author{
Sara Kiade$^\dag$, Gyordan Caminati$^\dag$, Michael Bosello$^\dag$, Flavio Pinzarrone$^\dag$, Davide Aguiari$^\dag$, Yvo Keuter$^\dag$,\\ Kei Long Wong$^\dag$, Ka Seng Chou$^\dag$, Aaesha AlShehhi$^\dag$, Junaid Halepota$^\dag$, Fares Alneyadi$^\dag$,\\and Giovanni Pau$^{\dag \S}$
\thanks{
$^\dag$Autonomous Robotics Research Center of the Technology Innovation Institute, Abu Dhabi, United Arab Emirates.
        E-mails:
        {\tt \{firstname.lastname\}@tii.ae}%
}
\thanks{
$^\S$Department of Computer Science and Engineering, University of Bologna, 40126 Bologna, Italy.
}
}

\markboth{}%
{Kiade \MakeLowercase{\textit{et al.}}: Monocular Autonomous Drone Racing From Lab to Field}

\maketitle

\begin{abstract}
Autonomous drone racing has advanced rapidly in research settings as the de facto benchmark for testing autonomous agility, but real competitions remain a major challenge. The A2RL~$\times$~DCL 2025 drone championship pushed this challenge further by requiring all teams to compete using identical onboard hardware, relying solely on a monocular rolling-shutter camera and the flight controller’s embedded IMU, without any external instrumentation. Beyond these sensing and computing constraints, teams also faced operational challenges typical of competitive racing environments, including limited testing opportunities at the venue and strict schedules that had to be followed throughout the race event. Furthermore, the competition took place during a public event, resulting in a largely unconstrained environment with continuously changing backgrounds, moving spectators, and other real-world disturbances.

This paper reports the technical details of the race and the lessons learned, and reviews the different approaches of the finalists. 
We also present the TII Racing system, which placed second in the Grand Challenge, the main time-trial event, and first in the Multi-Drone Race. We focus on the integration choices that enabled reliable high-speed flight in the field. The results show that classical, model-based methods can remain competitive when supported by accurate estimation, low latency, and careful integration.
\end{abstract}

\begin{IEEEkeywords}
Aerial Systems: Perception and Autonomy, Field Robots, Vision-Based Navigation.
\end{IEEEkeywords}

\IEEEpeerreviewmaketitle

\section{Introduction}
\label{sec:introduction}

\IEEEPARstart{A}{utonomous} drone racing is a comprehensive benchmark in applied aerial robotics, as it simultaneously stresses perception, state
estimation, planning, and control under real-world constraints. High speeds and accelerations introduce
motion blur, increased sensor noise, and significant aerodynamic effects that are
difficult to model. The difficulty increases when all modules must run in real time on embedded hardware. Here, latency and computational efficiency become as important as algorithmic performance.

Competitions have driven this field forward by tightening
constraints and forcing systems out of the lab. Early IROS Autonomous Drone Race
events~\cite{moon2017iros, moon2019challenges} saw top speeds below 1~m/s. The 2019
AlphaPilot/AIRR series~\cite{foehn2020alphapilot} introduced standardized hardware
and a \$1M prize, pushing average speeds to 6.8~m/s. In 2022, Swift~\cite{scaramuzza-nature}
became the first autonomous system to defeat human champion pilots head-to-head. It used a stereo camera and motion-capture supervision for training. Using a similar stereo-camera platform, our prior
work~\cite{bosello2026onyourown} extended competitive performance to uninstrumented arenas.

\begin{figure}
    \centering
    \resizebox{0.5\textwidth}{!}{%
        \includegraphics[
            width=30cm,
            trim=12cm 0cm 0cm 0cm,
            clip
        ]{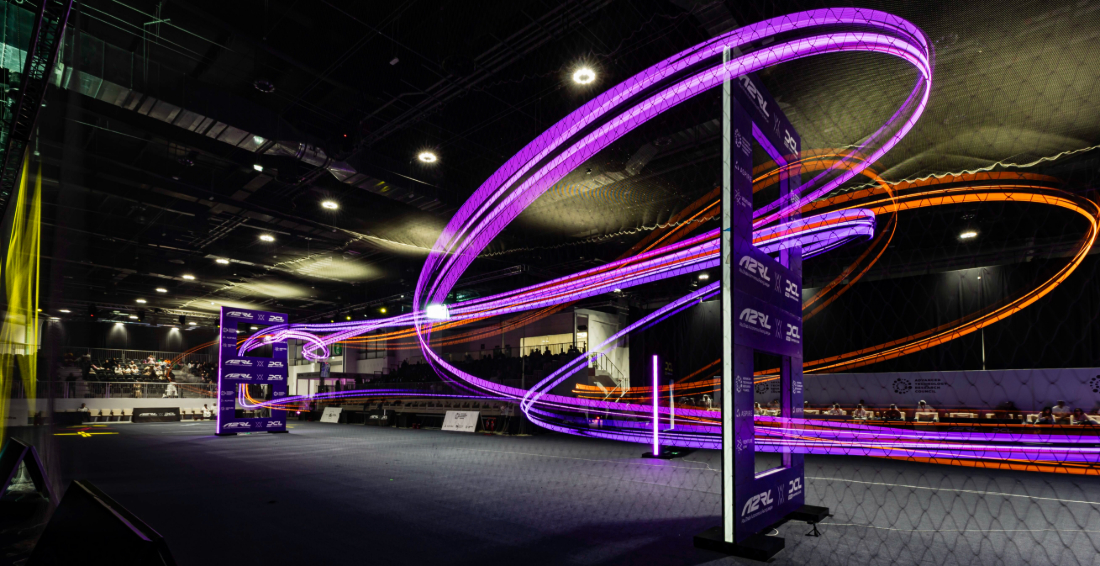}
    }
        \caption{
    A long-exposure frame from the Gold Multi-Drone Race outlining the trajectories executed by the drones. Image used with permission from ASPIRE.
    }
    \label{fig:beauty}
\end{figure}

The 2025 A2RL~$\times$~DCL championship~\cite{a2rl-dr} tightened the hardware
constraint further, restricting all teams to a single monocular
rolling-shutter camera and the flight controllers' embedded IMU, with no external
localization permitted at any stage. This sensor suite is similar to the one used by human FPV
pilots, and the championship was the first high-stakes international competition to enforce it for all teams. 

In this article, we provide a comprehensive analysis of the first A2RL drone race, and we describe the system developed by TII Racing for the competition,
where we achieved second place in the Grand Challenge, the main event of the championship (a two-lap time trial), and first place in the
Multi-Drone Race (Fig.~\ref{fig:beauty}). Our approach uses classical model-based control and state estimation. A significant portion of our effort went into system-level
optimization: real-time OS and ROS~2~\cite{macenski2022ros2} tuning, a custom publish-subscribe interface
for Betaflight (BF), and targeted configuration of the camera and of the low-level PID controller. Our results show that
classical methods remain competitive at this level when significant effort is invested in system integration.

The systems of all four finalists (including the one presented here) have been published, making A2RL Season~1 the first
autonomous drone racing competition where a direct, controlled comparison across
teams is possible under identical hardware. We exploit this by providing a
quantitative analysis of all race results alongside our system description.

The main contributions of this work are as follows:
\begin{itemize}
    \item We provide a detailed analysis of A2RL Season~1, thereby documenting key aspects of the competition that are necessary for interpreting and reproducing the reported results (Sec.~\ref{sec:a2rl}). We also present lap times and performance metrics extracted from official data, enabling a
    quantitative comparison across the solutions of all finalist teams
    (Sec.~\ref{sec:results}).

    \item We document the setup and the system-level optimizations required to achieve
    competitive performance under onboard constraints, including OS and
    middleware configuration, flight controller firmware modifications, and
    camera integration (Sec.~\ref{sec:systemoptimization}).

    \item We present the full onboard system that achieved first place in the AI Multi-Drone Race at the A2RL~$\times$~DCL 2025 championship, demonstrating performance competitive with professional pilots on a real 3D track, using monocular vision and classical, model-based control (Sec.~\ref{sec:software}).
\end{itemize}

\section{Related Work}
\label{sec:related}

The four finalists of the A2RL~$\times$~DCL 2025 championship published their own system designs (including this work), making this the first autonomous drone racing competition where a direct, controlled comparison across teams is possible. Despite identical hardware constraints, the four systems differ substantially across every stage of the pipeline. Table~\ref{tab:comparison} summarizes the main design choices. 

\begin{table*}[t]
\centering
\small
\setlength{\tabcolsep}{4pt}
\begin{tabular}{l l l l l}%
\toprule
 & \centering\arraybackslash\textbf{\makecell{TII Racing\\(Ours)}}
 & \centering\arraybackslash\textbf{MAVLab~\cite{bahnam2025monorace}}
 & \centering\arraybackslash\textbf{KAIST~\cite{azhari2025kaist}}
 & \centering\arraybackslash\textbf{Fly for Future~\cite{novak2025flyfor}} \\
\midrule

\textbf{\makecell[l]{Camera Stream}}
& 960$\times$540 @ 100~Hz
& 820$\times$616 @ 90~Hz
& 820$\times$616 @ 30~Hz
& not specified @ 60~Hz \\

\textbf{Perception}
& \makecell[l]{Keypoints + PAF \\(MobileNetV4)}
& \makecell[l]{Gate seg. (GateNet) + \\corner detect. (QuAdGate)}
& \makecell[l]{Keypoints \& bound. \\box (YOLOv8-Pose)}
& Keypoints (PAF U-Net) \\[6pt]

\textbf{State estimation}
& EKF (PnP + IMU)
& EKF (PnP + IMU)
& \makecell[l]{VIO (OpenVINS) + \\drift corr. KF (PnP)}
& \makecell[l]{VIO (VINS-Mono) + \\drift corr. LKF (PnP + IMU)} \\

\textbf{Planning}
& Pre-computed %
& ---
& Pre-computed (TOGT%
)
& Pre-computed \\

\textbf{Control}
& MPC %
& G\&CNet
& MPC
& MPC (LOL-NMPC) \\

\textbf{Control output}
& CTBR
& SRT
& CTBR
& CTBR \\

\textbf{Low-level firmware}
& Betaflight
& Indiflight (BF fork)
& Betaflight
& Betaflight \\

\textbf{Low-level control}
& PID (BF)
& ---
& PID (BF)
& PID (BF) \\

\textbf{ROS}
& Yes (Humble)
& No
& Yes (Noetic)
& Yes \\

\bottomrule
\end{tabular}
\caption{Comparison of the four A2RL 2025 finalist systems.
}
\label{tab:comparison}
\end{table*}

\subsection{A2RL Finalist Systems}
\label{sec:related_finalists}

\textit{MAVLab (TU Delft)}~\cite{bahnam2025monorace} won the Grand Challenge, the AI Drag Race, and the AI vs.\ Human tournament, becoming the first autonomous system to beat human champions in an independently organized head-to-head competition. Their system, MonoRace, segments gates with a U-Net (GateNet), extracts corners via line-segment intersection (QuAdGate), and fuses the resulting Perspective-n-Point (PnP) position and attitude estimates with IMU data in an Extended Kalman Filter (EKF). Path planning and control are handled by a Guidance-and-Control Network (G\&CNet), a deep Reinforcement Learning (RL) policy that outputs motor commands directly (i.e., Single Rotor Thrust---SRT) at 500~Hz on the flight controller, bypassing any intermediate control loop. Another distinctive component is a self-supervised offline extrinsic camera calibration based on IoU maximization between reprojected gate masks and observed segmentations, requiring no external ground truth. 

\textit{KAIST}~\cite{azhari2025kaist} finished third in the Grand Challenge and second in the Gold Multi-Drone Race. Their pipeline follows a classical modular structure. A YOLOv8-Pose network detects gate bounding boxes and inner corner keypoints in a single forward pass. Detected corners are matched to the known gate map and passed to a PnP solver to produce gate-referenced position estimates, which are fused with OpenVINS Visual-Inertial Odometry (VIO) in a Kalman filter to correct translational drift. The race trajectory is generated offline using the Time-Optimal Gate-Traversing (TOGT) planner
and tracked by a nonlinear Collective Thrust and Body Rate (CTBR) Model Predictive Controller (MPC). A perception-aware heading planner adjusts yaw to maintain gate visibility throughout the race, reducing the risk of state estimation failure at high speed. 

\textit{Fly for Future (CTU Prague)}~\cite{novak2025flyfor} finished fourth in the Grand Challenge and in the Gold Multi-Drone Race. Their system uses VINS-Mono as a VIO backbone and corrects drift with a novel explicit drift model that estimates and compensates for translational, rotational, linear velocity, and angular velocity errors through a Linear Kalman Filter (LKF), with IMU data fused directly into the attitude estimate. Gate corners are detected using a U-Net-based network that outputs corner keypoint heatmaps and edge vector fields directly, from which gate candidates are assembled and matched to known gate positions. A time-optimal trajectory is planned offline using a point-mass model and tracked by LOL-NMPC,
a nonlinear MPC formulation that integrates low-level actuator dynamics, producing CTBR setpoints.

\section{A2RL~$\times$~DCL Competition}
\label{sec:a2rl}

The 2025 A2RL~$\times$~DCL Autonomous Drone Race, organized by ASPIRE in collaboration with the Drone Champions League (DCL), was the first open, international, and high-stakes (USD~1M prize pool) autonomous drone racing competition since the AlphaPilot/AIRR series in 2019, and the first such event to enforce a sensor suite and a high-performance platform similar to the ones used by human FPV pilots. 

\subsection{Competition Phases}
To compete in the race, teams first had to register online and submit an autonomous flight demonstration video alongside a system description. Participation was open to everyone, including academic and industrial teams.

Submissions were then evaluated by ASPIRE, DCL, and external robotics experts, who selected the teams admitted to the qualification rounds. The organizers reported more than one hundred submissions.

Qualifications were held in Abu Dhabi in two sessions: November 2024 and January 2025. To advance, teams had to autonomously pass through at least three gates during one of the two sessions. During the November qualifications, teams could choose between the monocular camera used at the final race (Arducam IMX219) and an Intel RealSense T265 stereo camera, while the January qualifications featured only the monocular camera. The qualification sessions were also an opportunity for the teams to test the race platform and submit feedback to the organizers. 

\begin{figure}
    \centering
    \includegraphics[width=0.48\textwidth]{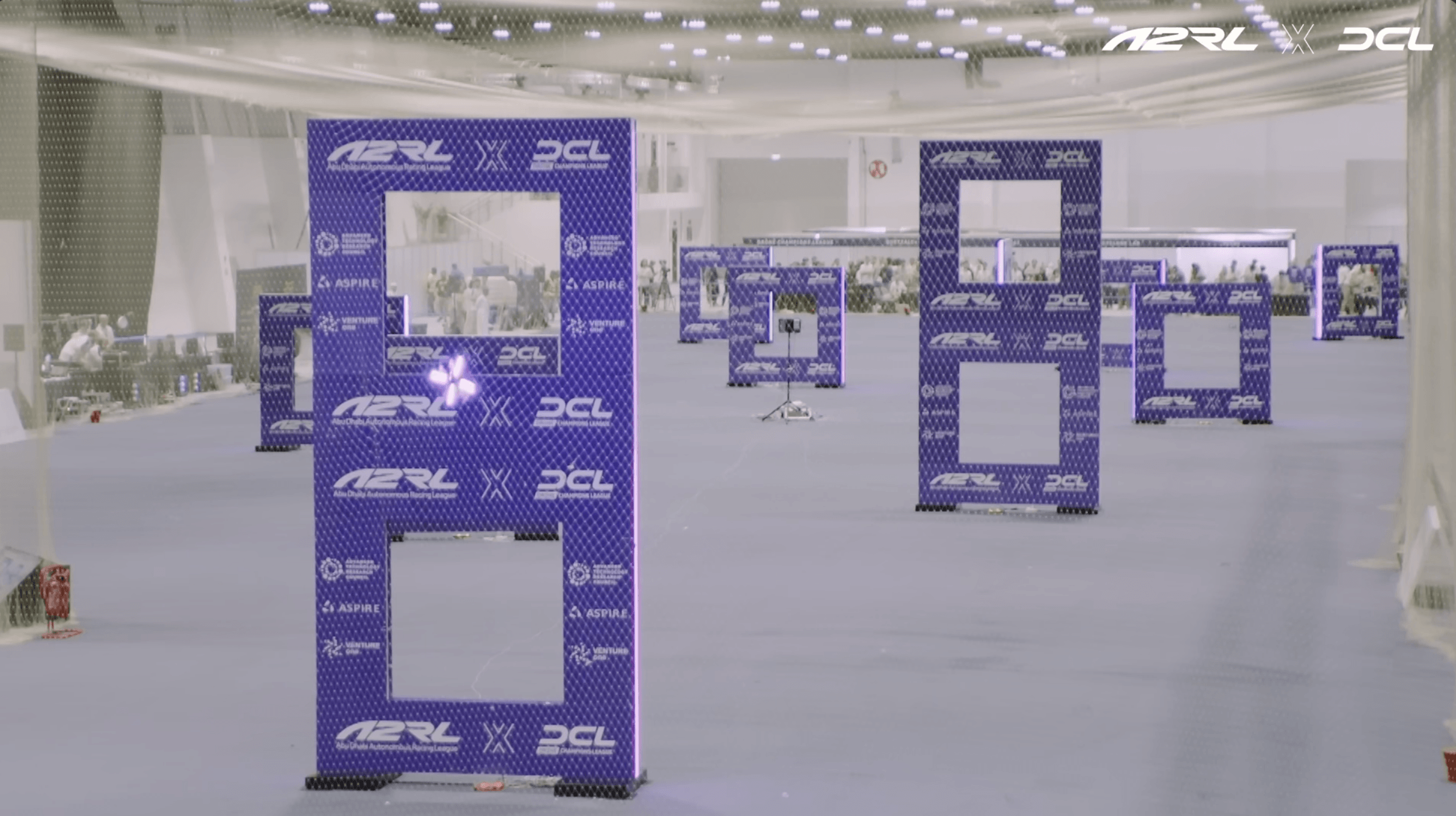}
        \caption{
    The track at the venue during the finals. Image used with permission from ASPIRE.
    }
    \label{fig:venue}
\end{figure}

Qualified teams competed at the final racing event, held at the Abu Dhabi National Exhibition Centre (ADNEC) from April 10 to 12, 2025. Ten days before the event, the track was set up at the race venue (Fig.~\ref{fig:venue}) to allow the teams to prepare and test their solutions in advance.

\subsection{Hardware}
\label{sec:a2rl-hw}
All teams used the same hardware platform, provided by ASPIRE and DCL, and no physical modifications were permitted. 
Each team received four drones and two sets of spare parts. Before the last day of competition, the finalists received two additional drones, bringing the total to six.

Each team could choose up to three different pitch angles for the camera mount, whether to have a line-driver for the serial cable connecting the FCU and the companion computer, and whether to have a plain or shielded camera cable.

The organizers provided a dedicated repair team. Teams could supervise repairs and request minor adjustments that did not alter the platform design, such as tightening screws, but could not add or remove parts.

Batteries and propellers were also provided by the organizers. Each team had its own dedicated set of propellers to be reused when possible, while the batteries were shared among teams and not distinguishable through labels. On April 10, at the beginning of the public event, all the batteries were replaced with brand new ones. 

The drone was limited to monocular vision and IMU data as the only sensors, with all computation running onboard in real time. Compared to prior systems~\cite{scaramuzza-nature,bosello2026onyourown}, which used stereo cameras or had access to external motion capture, this was a considerably more constrained setup. Full hardware details are provided in Sec.~\ref{sec:platform}.

\subsection{Track and Gates}
\begin{figure}[t]
    \centering
    \input{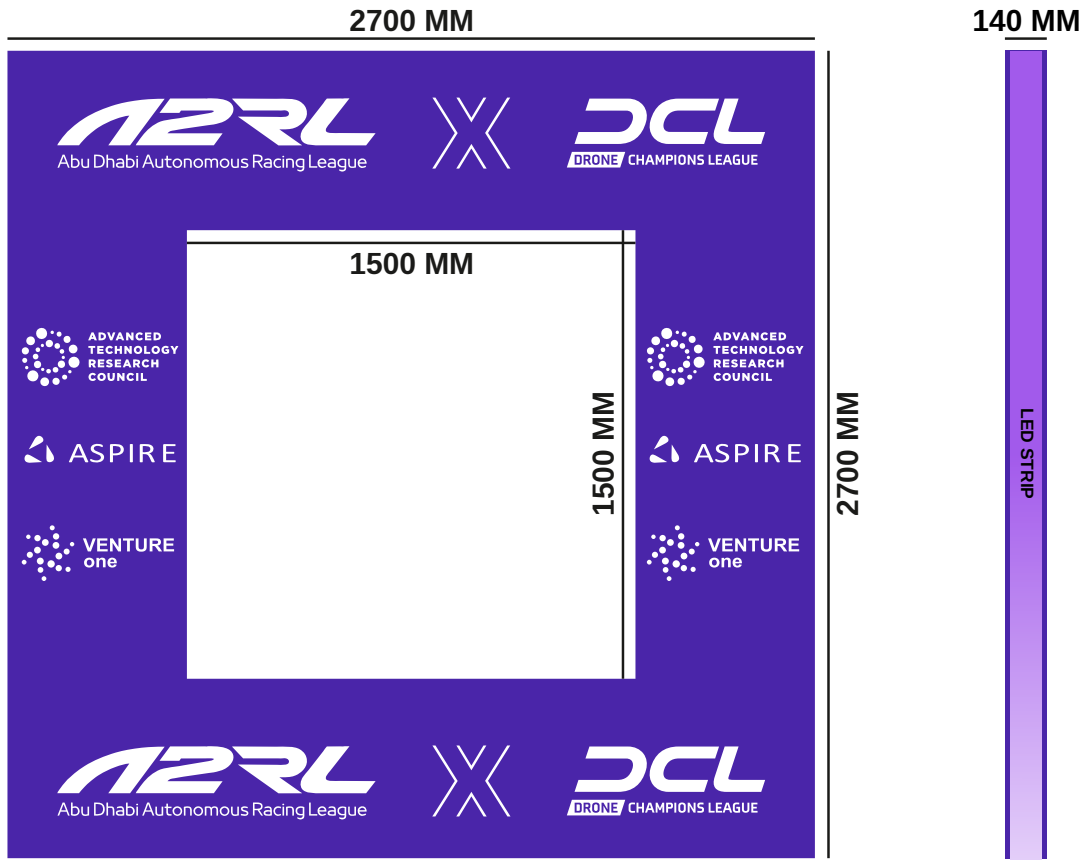}
    \caption{Gate measurements and graphics from the front view (left) and the side view (right).}
    \label{fig:gate}
\end{figure}

The Grand Challenge, AI vs.\ Human, and Multi-Drone Race all used the same 170\,m loop track consisting of 11 gates per lap (22 gates over two laps). The track featured a Split-S maneuver and long stretches between gates. The gate positions and orientations used in these challenges are listed in Table~\ref{tab:gate_positions}. The Drag Race used a different configuration, as detailed in Table~\ref{tab:drag_gates}. 
Gate positions and passing order were shared with the teams in advance, with a stated uncertainty of up to $\pm$20\,cm horizontally. All gates were identical in design, finished in a uniform color, and equipped with RGB LED strips. Teams received the gate specifications (Fig.~\ref{fig:gate}) before the event and were permitted to build replicas for training. 

In all challenges, a flat, 15\,cm high podium was provided as the starting platform. Although starting positions were fixed, the teams were free to choose their preferred starting heading.

\begin{table}[t]
\centering
\small
\caption{Gate positions and orientations. DG stands for Double Gate (two gates stacked vertically). The bottom part of DG1 was not used. The starting position was $(8,22)$. ``\#'' indicates the traversal order.} 
\label{tab:gate_positions}
\begin{minipage}{0.48\linewidth}
\centering
\footnotesize
\begin{tabular}{>{\columncolor{gray!15}}c c c c}
\toprule
\textbf{\#} & Gate & $p(x,y)$ & Rot \\
\midrule
1 & G1 & (14, 25) & 35$^\circ$ \\
2 & G2 & (30, 19) & -15$^\circ$ \\
3 & G3 & (46, 22) & 10$^\circ$ \\
4 & DG1 & (63, 20) & 0$^\circ$ \\
5/6 & DG2 & (85, 18) & 0$^\circ$ \\
\bottomrule
\end{tabular}
\end{minipage}
\hfill
\begin{minipage}{0.48\linewidth}
\centering
\footnotesize
\begin{tabular}{>{\columncolor{gray!15}}c c c c}
\toprule
\textbf{\#} & Gate & $p(x,y)$ & Rot \\
\midrule
7 & G4 & (68, 13) & 15$^\circ$ \\
8 & G5 & (55, 7) & 0$^\circ$ \\
9 & G6 & (37, 12) & 0$^\circ$ \\
10 & G7 & (19, 7) & 0$^\circ$ \\
11 & G8 & (9, 14) & 90$^\circ$ \\
\bottomrule
\end{tabular}
\end{minipage}
\end{table}

\begin{table}[t]
    \caption{Gate positions and orientations for the Drag Race. ``\#'' indicates the traversal order. Teams could choose which G2 they wanted to traverse.}
    \label{tab:drag_gates}
    \centering
    \begin{tabular}{>{\columncolor{gray!15}}c >{\columncolor{gray!15}}c c c c}
    \toprule
    \# Team A &  \# Team B & Gate & $p(x,y)$ & Rot \\
    \midrule
    0 & -- & StartA & $(3.0,3.0)$ & -- \\
    1 & 3 & G1     & $(6.9,4.0)$ & $14^\circ$ \\
    2 & 2 & G2    & $(46.5,15.9)$ & $14^\circ$ \\
    2 & 2 & G2bis    & $(47.5,12.1)$ & $14^\circ$ \\
    3 & 1 & G3     & $(87.1,24.0)$ & $14^\circ$ \\
    -- & 0 & StartB & $(91.0,25.0)$ & -- \\
    \bottomrule
    \end{tabular}
\end{table}

\subsection{Challenges}
\label{sec:challenges}
The racing event comprised four challenges. The AI Grand Challenge and the AI Multi-Drone Race followed the scoring system described in Sec.~\ref{sec:scoring}, while the head-to-head formats used their own advancement rules.

\paragraph{AI Grand Challenge}
It was the main event and consisted of individual time trials over two laps of the approximately 170\,m track, covering 22 gates per attempt. The competition ran as a three-stage elimination: Quarterfinals (14 teams, April~10), Semifinals (8 teams, April~11), and Final (4 teams, April~12). 

Each team received two 15-minute slots per stage within which any number of attempts were allowed. Timing ran from the first to the last gate; skipping a gate was treated as a crash, with time counted only up to the last gate correctly passed. Positions 1--4 were determined solely by the Final, while positions 5--14 were determined by each team's best result in the Quarterfinals or Semifinals.

\paragraph{AI vs.\ Human}
The four Grand Challenge finalists competed against the four fastest professional human 
FPV pilots from the DCL FPV Final in a head-to-head knockout tournament on the same track. In the first round, each match paired one autonomous drone against one human-piloted drone. The drone with the faster time advanced. If both drones crashed, the one that had passed more gates advanced; if they crashed at the same gate, the drone that reached it faster advanced. The losing semifinalists raced for third place.

\paragraph{AI Multi-Drone Race}
The eight teams from the Grand Challenge Semifinals raced simultaneously in groups of four.
The top four teams in the Grand Challenge Semifinal ranking were admitted to the Gold Race, while the next four teams competed in the Silver Race. Each group flew a single race.

After all teams signaled they were ready, a countdown started, after which the drones took off from adjacent starting podiums. Timing started when each drone passed the first gate, so the time to reach it was not taken into account in the final score.

\paragraph{AI Drag Race}
The Drag Race used a short, near-linear track composed of a start gate, two parallel mid-course gates, and a finish gate. Only teams able to autonomously complete a full lap of the Grand Challenge track, or to reliably pass a gate at 15\,m/s or more, were admitted. The two drones started from opposite ends of the track, with each team's start gate serving as the opponent's finish gate. Each team could choose which middle gate to pass, with a potential head-on collision if both teams selected the same gate; crossing the finish gate without passing either middle gate led to disqualification. Teams were paired by draw and competed in bracket elimination, with race time measured from the start gate to the finish gate; the faster team advanced. If both drones collided, the team that had passed its middle gate first advanced.

\subsection{Scoring}
\label{sec:scoring}
Across all challenges, teams scored one point per gate passed in the correct order and direction. A complete lap counted as 11 points; a complete two-lap race counted as 22. Rankings were determined first by total points, then by fastest race time. Teams that could not complete a full race were still ranked by the number of gates passed, with their time taken as the elapsed time until the last gate successfully passed.

In every race, the total time was taken from the first gate of the first lap (G1) to the last gate of the second lap (G8). Note that the time from the starting podium to G1 was not taken into account, and the first lap time was from G1 to G8, while the second lap time was from G8 to G8 (i.e., it was longer, as it included the G8 to G1 sector).

\subsection{Prize Pool}
The total prize pool was USD~1,000,000, distributed across all four challenges. In the Grand Challenge, prize eligibility was divided into three tiers (Base, Standard, Premium) based on achieved race times, with finalists required to confirm their tier during the Final. The prize pool of each race was distributed among all ranking positions and participating teams that met the minimum performance required by the organizers.

\subsection{Field Conditions}
\label{sec:field}
Unlike laboratory experiments, the competition imposed the operating conditions typical of a field deployment. Track access was organized in time slots shared among teams on a fixed schedule, so every software change had to be prepared, deployed, and evaluated within a few slots per day. No motion capture or other ground truth was available: performance could be assessed only from onboard logs, video, and the official timing. The venue lighting and background differed from the teams' laboratories and changed between the test days and the public event, when spectators moved around the track. Drones were repaired by the organizers' team, batteries were shared among teams, and the wireless links between the drones and the teams' ground stations were exposed to interference from other equipment, including the FPV video transmitters.

\section{Platform}
\label{sec:platform}

\begin{figure}
    \centering
    \includegraphics[width=\linewidth]{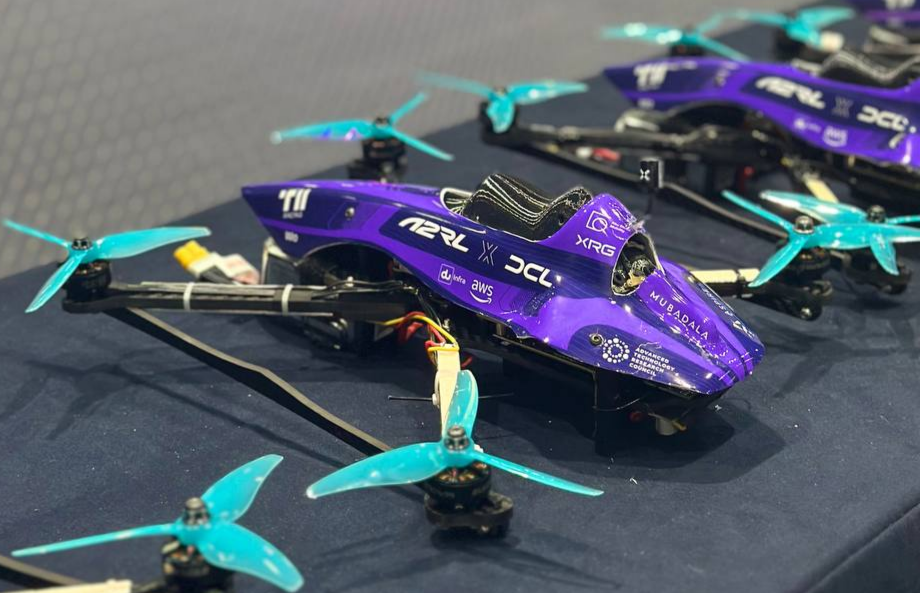}
    \caption{One of the TII Racing drones used during the competition.}
    \label{fig:drone_pic}
\end{figure}

The competition hardware was identical across all teams and selected by the organizers, as introduced in Sec.~\ref{sec:a2rl-hw}. The drone (Fig.~\ref{fig:drone_pic}) features an asymmetric frame designed by DCL. Its geometry and dimensions are reported in Fig.~\ref{fig:frame}. 
The total weight, including battery, propellers, and battery strap, is approximately 1033\,g. The drone is powered by four XNOVA Black Thunder 2207 2100KV motors. It uses Gemfan Hurricane 51466\,V2 5-inch propellers. The main compute unit is an NVIDIA Orin NX 16GB mounted on a Seeed Studio A603 carrier board. The navigation sensor suite consists of a forward-facing Arducam B0179 IMX219 monocular RGB camera (for which we chose $30^\circ$, $40^\circ$ and $50^\circ$ pitch mounts) and the IMU embedded in the Foxeer H7 flight controller (FCU). The FCU, which supports the Betaflight and ArduPilot firmware, communicates with the onboard computer over a serial link. An HDZero Nano 90 FPV camera and its video transmitter are mounted on the drone to stream live footage to the audience; the same RF signal is used by the ImmersionRC LapRF system to measure lap times. Batteries (Tattu R-Line v5.0 1400\,mAh 6S 150C) and propellers were issued by the organizers at the start of each session and were identical for all teams. The full bill of materials is listed in Table~\ref{tab:platform}.

\subsection{Assembly and Integration}
\label{sec:assembly}

Several teams reported problems during the competition related to serial communication instability, camera signal corruption, and IMU saturation. Apart from isolated cases of loosened flight controller nuts during the test days (Sec.~\ref{sec:lessons}), we did not encounter these issues, which we attribute to deliberate care during assembly. 
We supervised the build process, asking the builders to follow a set of best practices that we believe contributed to system reliability throughout the event: cables were kept short, disentangled, and clear of interfering components. For example, we instructed the builders not to twist the serial connection cables, as this could introduce crosstalk and lead to communication instability. The camera cable was routed away from the Matek BEC12S-PRO, as keeping the camera MIPI cable too close to the BEC resulted in images with artifacts. The camera cable was also kept from touching the frame and other vibrating parts, to avoid wear and intermittent contacts. The FCU was secured by fully tightening its mounting nuts to prevent loosening under vibration. We believe this prevented the IMU saturation reported by other teams. Finally, all solder joints were inspected and insulated, as contact between bare conductors and the conductive carbon fiber frame can introduce unintended current paths.

After each crash or repair, we inspected the frame for deformation. The carbon fiber bends and becomes misaligned easily under impact, and a warped frame causes the drone to sit unevenly on the starting podium. Because our state estimation initialization assumes that the drone is flat at takeoff, frame deformation directly corrupts both the initial attitude estimate and the camera extrinsic calibration. We manually straightened the frame before each session so that the drone sat flat.

\begin{table}[h]
    \centering
    \caption{
    Bill of Materials
    }
    \iftrue
\renewcommand{\arraystretch}{1.05}
\setlength{\tabcolsep}{6pt}
\small

\begin{tabular}{
>{\raggedright\arraybackslash}m{2.1cm}
>{\raggedright\arraybackslash}m{1.6cm}
>{\raggedright\arraybackslash}m{3.6cm}
}
\toprule
\textbf{Component} & \textbf{Producer} & \textbf{Model} \\
\midrule
\textbf{ESC} & Foxeer & Reaper F4 128K 65A \\
\midrule
\textbf{FCU} & Foxeer & H7 MPU6000 \\
\midrule
\textbf{RC Receiver} & ImmersionRC & Ghost Atto \\
\midrule
\textbf{Battery} & Tattu & R-Line v5.0 1400mAh 22.2V 150C 6S \\
\midrule
\textbf{Computer} & NVIDIA & Orin NX 16GB \\
\midrule
\textbf{Carrier board} & Seeed Studio & A603 \\
\midrule
\textbf{BEC} & Matek & BEC12S-PRO \\
\midrule
\textbf{Camera} & Arducam & B0179 IMX219 \\
\midrule
\textbf{FPV Camera} & HDZero & Nano 90 \\
\midrule
\textbf{VTX} & HDZero & Race V3 \\
\midrule
\textbf{VTX Antenna} & Foxeer & 5.8G Micro Lollipop \\
\midrule
\textbf{Frame} & DCL & A2RL~$\times$~DCL \\
\midrule
\textbf{Motors} & XNOVA & Black Thunder 2207 2100KV \\
\midrule
\textbf{Propellers} & Gemfan & Hurricane 51466 V2 \\
\bottomrule
\end{tabular}
\fi

    \label{tab:platform}
\end{table}

\begin{figure}
    \centering
    \def\svgwidth{0.6\linewidth}
    \begingroup%
  \makeatletter%
  \providecommand\color[2][]{%
    \errmessage{(Inkscape) Color is used for the text in Inkscape, but the package 'color.sty' is not loaded}%
    \renewcommand\color[2][]{}%
  }%
  \providecommand\transparent[1]{%
    \errmessage{(Inkscape) Transparency is used (non-zero) for the text in Inkscape, but the package 'transparent.sty' is not loaded}%
    \renewcommand\transparent[1]{}%
  }%
  \providecommand\rotatebox[2]{#2}%
  \newcommand*\fsize{\dimexpr\f@size pt\relax}%
  \newcommand*\lineheight[1]{\fontsize{\fsize}{#1\fsize}\selectfont}%
  \ifx\svgwidth\undefined%
    \setlength{\unitlength}{1584.63848877bp}%
    \ifx\svgscale\undefined%
      \relax%
    \else%
      \setlength{\unitlength}{\unitlength * \real{\svgscale}}%
    \fi%
  \else%
    \setlength{\unitlength}{\svgwidth}%
  \fi%
  \global\let\svgwidth\undefined%
  \global\let\svgscale\undefined%
  \makeatother%
  \begin{picture}(1,1.04730988)%
    \lineheight{1}%
    \setlength\tabcolsep{0pt}%
    \put(0,0){\includegraphics[width=\unitlength,page=1]{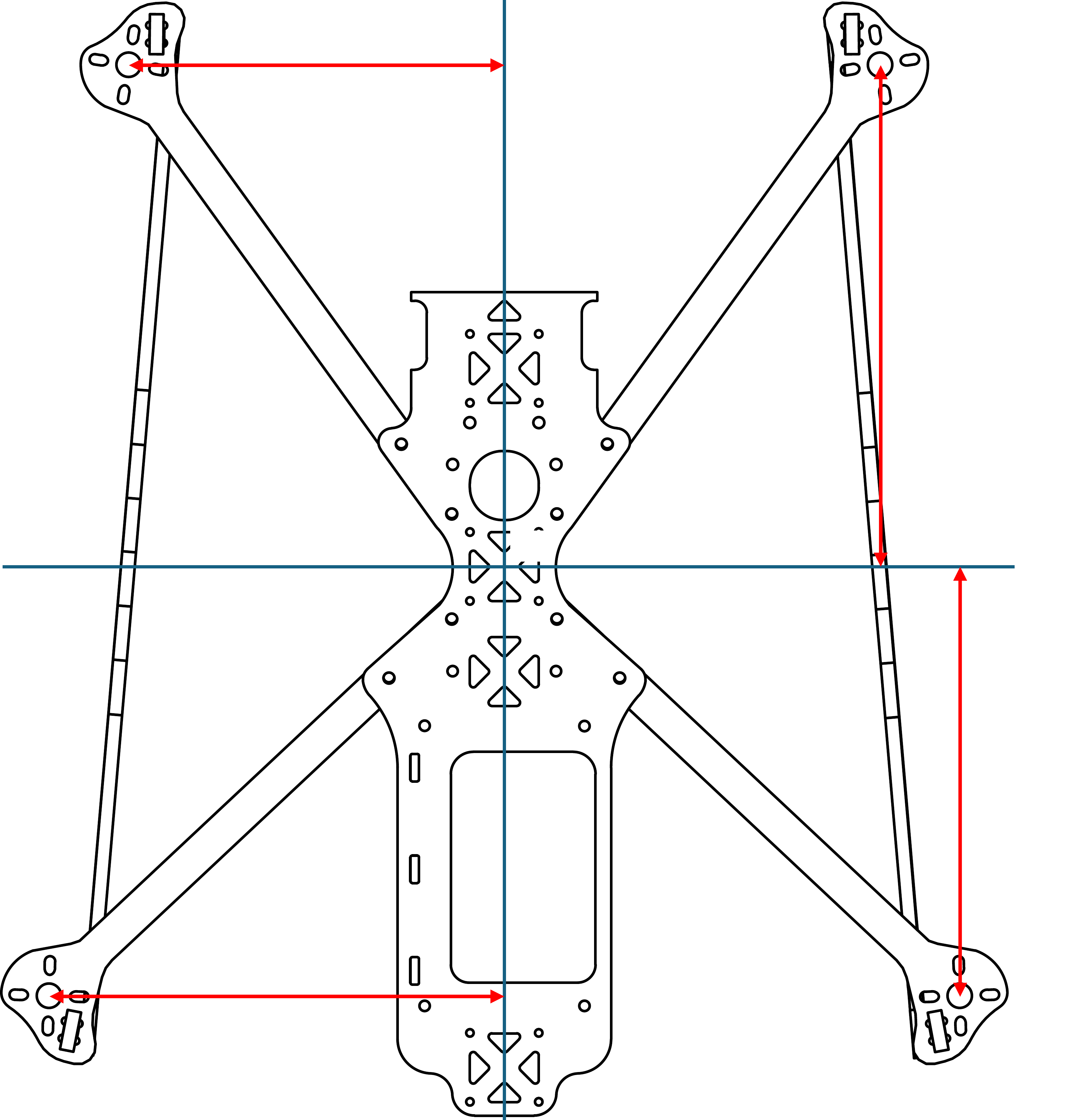}}%
    \put(0.47918133,0.52692305){\color[rgb]{0.08235294,0.37647059,0.50980392}\makebox(0,0)[lt]{\lineheight{1.25}\smash{\begin{tabular}[t]{l}\textbf{FC}\end{tabular}}}}%
    \put(0.91333871,0.30447484){\color[rgb]{1,0,0}\makebox(0,0)[lt]{\lineheight{1.25}\smash{\begin{tabular}[t]{l}0.12\end{tabular}}}}%
    \put(0.25884874,0.99927053){\color[rgb]{1,0,0}\makebox(0,0)[lt]{\lineheight{1.25}\smash{\begin{tabular}[t]{l}0.11\end{tabular}}}}%
    \put(0.19754769,0.0678278){\color[rgb]{1,0,0}\makebox(0,0)[lt]{\lineheight{1.25}\smash{\begin{tabular}[t]{l}0.13\end{tabular}}}}%
    \put(0.83999233,0.73990538){\color[rgb]{1,0,0}\makebox(0,0)[lt]{\lineheight{1.25}\smash{\begin{tabular}[t]{l}0.15\end{tabular}}}}%
  \end{picture}%
\endgroup%

    \caption{
    Schematic of the drone's frame, with measurements (in meters).
    }
    \label{fig:frame}
\end{figure}
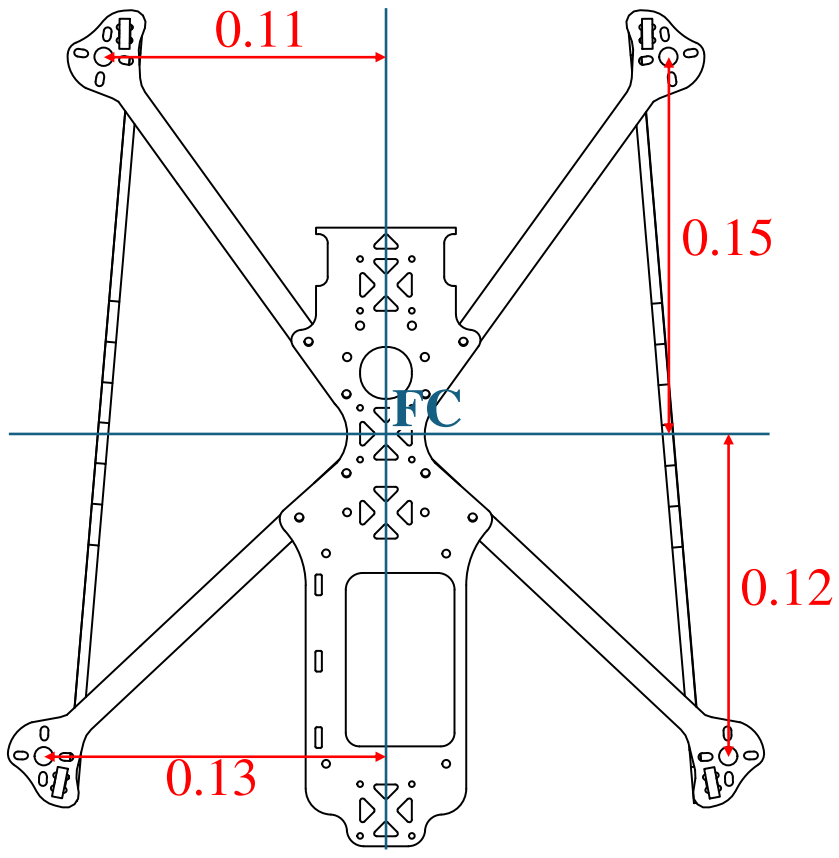

\section{System Optimization}
\label{sec:systemoptimization}
Several optimizations were applied at the OS, middleware, flight controller, and camera levels to reduce latency and jitter throughout the perception and control pipeline.

\subsection{Jetson Orin NX Configuration}
The Jetson Orin NX runs JetPack 5.1.4 (Ubuntu 20.04) with the kernel recompiled with real-time patches, enabling preemptive scheduling and bounded interrupt latency.

The system timer interrupt frequency is set to 1000~Hz, reducing the minimum schedulable time quantum.

The CPU is pinned to its maximum frequency, eliminating dynamic frequency scaling as a source of jitter. The power mode is set to MAXN, enabling all CPU and GPU cores at full performance.

The NVIDIA Image Signal Processor (ISP) and NVIDIA Video Image Compositor (VIC) are configured at maximum frequency, reducing hardware-side frame processing latency.

\subsection{ROS 2}
ROS~2 is often regarded as a source of latency in real-time robotics systems, and replacing it with a lightweight custom middleware is a common approach. We retained ROS~2 Humble for its modularity and tooling ecosystem, and reduced its overhead through targeted optimizations, showing that, with the right configuration, it can support a high-rate perception and control pipeline without becoming a bottleneck. 
In its default configuration, ROS~2 introduces serialization cost and scheduling jitter that are incompatible with low-latency pipelines. The optimizations below bring this cost to an acceptable level.

The most impactful change is the use of intra-process communication across the perception pipeline. This was needed to process image messages efficiently, as they are the largest messages in the pipeline. When nodes are composed into a single process, ROS~2 bypasses serialization and passes shared memory pointers directly between publishers and subscribers. The camera driver, image recorder, and keypoint detector nodes are composed into a single process and spun on a shared multi-threaded executor. The bag recorder runs on a dedicated executor in a separate thread to avoid introducing jitter into the perception pipeline.

All time-critical nodes, including the camera driver, keypoint detector, and pose estimator, are implemented in C++ to avoid Python interpreter overhead.

Custom message types further reduce per-message cost. The standard \texttt{std\_msgs/Header} is replaced with a \texttt{uint64} timestamp in microseconds. Messages on the critical path use fixed-size arrays and avoid nested structures, minimizing heap allocation and serialization time.

Compiling the stack with \texttt{colcon} in release mode (\texttt{CMAKE\_BUILD\_TYPE=Release}) significantly reduced execution time. The most impactful effect was reducing the MPC latency from $\sim$2.5\,ms to $\sim$1\,ms.

\subsection{Betaflight Optimization}
\label{sec:bfoptim}
The flight controller runs a customized version of Betaflight~4.5.1. The core firmware modification introduces a publish-subscribe communication interface over MSP, replacing the polling-based interaction used in the standard Betaflight firmware.

Sensor streams, such as the IMU stream, are registered as subscriptions on the flight controller side; the FC pushes updates autonomously at the configured rate without waiting for a request, halving the serial delay and bandwidth usage.
Each subscription is assigned a priority index, with lower indices served first over the serial link. Streams are sorted by decreasing frequency before priority assignment, so that higher-rate data (e.g., IMU) is always served before lower-rate data (e.g., battery).
In the race configuration, the serial link operates at 1~MBaud over \texttt{/dev/ttyTHS0}, and IMU data is streamed at 500~Hz.

\subsection{Betaflight PID \& Filter Tuning}
\label{sec:bfpid}

Filter and PID tuning in Betaflight is typically performed as an iterative process, in which the filtering configuration is first established to suppress motor and structural noise, followed by tuning of the PID gains. The filters are then refined to reduce unnecessary delay while maintaining adequate noise attenuation. This process may be repeated until a satisfactory result is reached.

Before starting the tuning process, we analyzed the default configuration to determine which settings were relevant to our use case and which could be safely left untouched. This analysis highlighted a few critical settings that must match the hardware configuration, and others that were not applicable to our setup.

\paragraph{Default Configuration}
Following the Betaflight tuning guide~\cite{betaflight-tuning}, we selected the recommended settings for our MCU/IMU combination, enabling bidirectional DSHOT, an 8~kHz PID loop, and DSHOT600. This configuration matches the computational throughput of the MCU to the sampling frequency of the IMU.
Conversely, we deliberately disabled one of the most common tuning options: feedforward. Betaflight's PID loop corrects the error between the commanded and measured angular rates; being inherently reactive, it generates a corrective output only once an error is measured, introducing an unavoidable lag between a stick input and the corresponding motor response. To reduce this lag, Betaflight provides a feedforward (FF) term that estimates the derivative of the pilot's stick input and injects a proportional motor response in anticipation of the resulting error. Since this term is designed to compensate for the dynamics of human stick input, it is ineffective, and potentially harmful, in autonomous flight: the MPC already anticipates the vehicle dynamics, and its setpoints arrive as a piecewise-constant stream at the controller rate, whose numerical derivative produces spikes rather than useful anticipation.

\paragraph{Filter Tuning}
The default Betaflight filtering configuration is fairly conservative, typically yielding a clean gyro signal at the cost of increased latency. Filter tuning was repeated multiple times to reduce delay while maintaining an adequate level of noise attenuation.
While Betaflight typically filters only the gyro signal, in our configuration we additionally tuned the only low-pass filter available for the accelerometer.

\paragraph{PID Tuning}
Finally, starting from the stock Betaflight gains, PID tuning was performed without feedforward, while the following features were enabled: I-term relaxation, anti-gravity, I-term rotation, throttle boost, dynamic idle, TPA mode PD, VBat sag compensation, thrust linearization, and dynamic damping. Tuning flights consisted of thrust pumps, alternating the throttle between its minimum and maximum, and body-rate sweeps, repeatedly commanding each axis from its minimum to its maximum rate. The response of each axis, in particular the time required to reach the setpoint, was evaluated on the blackbox logs with PIDtoolbox~\cite{pidtoolbox}, and the gains were adjusted to reduce it.

\subsection{Arducam}

The Arducam IMX219 is connected to the Jetson Orin NX via a MIPI CSI-2 interface. Frames are captured through a GStreamer pipeline using NVMM memory, which reduces CPU overhead during acquisition by minimizing unnecessary data copies in the capture stage. The format conversion and the creation of the ROS message are still handled on the CPU before the frame is forwarded to the detection pipeline.

The camera is configured to stream at $960 \times 540$ pixels at 100~fps in NV12 format, with fixed exposure, gain, and ISP digital gain, set to \texttt{exposuretimerange=5000000} (i.e., 5\,ms), \texttt{gainrange=5}, and \texttt{ispdigitalgainrange=1} respectively. 

Fixed exposure is necessary for reliable keypoint detection. Auto exposure introduces frame-to-frame brightness variability that degrades detection consistency under the mixed lighting of an indoor arena during a public event. The effect on motion blur is equally significant: under auto exposure, the ISP increases exposure time in darker regions of the track, which directly increases blur at high speeds and makes keypoint detection unreliable. 

Two hardware image artifacts were resolved during integration. The first was a red tint caused by an incompatibility in NVIDIA's ISP pipeline, corrected by applying an official Arducam patch to the ISP driver. The second was a bad pixel artifact, producing white dots in the image, fixed by enabling bad pixel correction in the ISP configuration (\texttt{badPixelCorrection.v6[0].Or2Mode = 1}). More generally, MIPI cable routing contributed to image quality issues: the CSI-2 cable is sensitive to electromagnetic interference, and routing it close to the BEC or other high-current components can cause image distortion and data transmission failures. Keeping the cable away from these components eliminated this class of problem. Among the options offered by the organizers (Sec.~\ref{sec:a2rl-hw}), we chose the short, plain (unshielded) camera cable.

\section{Software}
\label{sec:software}
\begin{figure*}
    \centering
    \scalebox{0.75}{
        \includegraphics{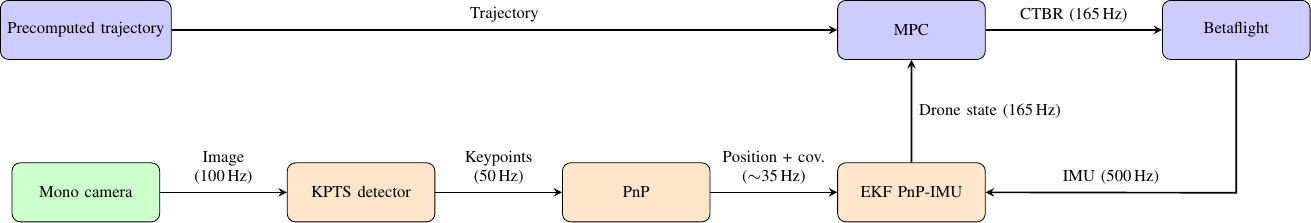}
    }
    \vspace{1em}
    \caption{
    Architecture diagram illustrating the data flow between the main hardware and software components, with the message rates measured during the race.} 
    \label{fig:schematics}
\end{figure*}

The stack runs on ROS~2 and builds directly on the architecture presented in~\cite{bosello2026onyourown}, adapted for a monocular camera and a redesigned state estimator that eliminates the dependence on VIO. The stack includes four modules: perception, state estimation, planning, and control. Communication between the flight controller and the onboard computer uses the MultiWii Serial Protocol (MSP) over a 1\,MBaud serial connection. A diagram of the full data flow is shown in Fig.~\ref{fig:schematics}.

\subsection{Perception}

Gate localization is performed by a single neural network that jointly predicts keypoint heatmaps and Part Affinity Fields (PAFs)~\cite{cao2017paf}.
PAFs, originally introduced for human pose estimation, encode the direction and connectivity between corner pairs as vector fields and are used at inference time to group corner candidates into gate detections via bipartite matching with the Hungarian algorithm.
The application of PAFs to drone racing gate detection was demonstrated in~\cite{foehn2020alphapilot}.

The backbone is a MobileNetV4-Small~\cite{qin2024mobilenetv4} with a width multiplier of $0.5$, pretrained on ImageNet, with two lightweight decoder heads for heatmaps and PAFs. 
The classification head of the pretrained backbone is replaced by the two decoder heads and the full model is fine-tuned on a custom dataset collected and labeled for the A2RL gate design. The dataset was expanded incrementally to a final total of 22,000 images through repeated training and flight-testing cycles. 
After each training round, the model was deployed in flight tests and new images were collected. Frames containing detection errors were selected and relabeled, then incorporated into the training dataset for the next training round. 
The decoder heads upsample features through two stages, each consisting of bilinear interpolation with a scale factor of four followed by a pointwise ($1 \times 1$) convolution block. The two stages produce 32 and 16 feature channels, respectively, keeping the parameter count low. 
Rather than using multi-scale skip connections as in the U-Net architecture, we extract only the deepest feature map from the backbone.
The full model contains 373,836 trainable parameters, of which 32,844 belong to the two decoder heads. 
Input images are resized to $960 \times 544$, and the keypoint heatmaps and PAFs are predicted at $480 \times 272$, corresponding to an output stride of two.

At deployment, the model is exported to a TensorRT engine in half precision (FP16) and executed via a dedicated CUDA stream. With a batch size of one, the measured inference latency in the ROS~2 node is $4.5\,\mathrm{ms}$ on an NVIDIA Jetson Orin NX running JetPack 5.1.4.

\subsection{State Estimation}

The state estimation pipeline replaces the two-stage VIO-plus-drift-correction architecture of our previous stack~\cite{bosello2026onyourown} with a single EKF that fuses PnP gate detections directly with high-rate IMU measurements. Removing the VIO dependency eliminates a source of drift that was difficult to bound in monocular settings and simplifies the pipeline to two components: a PnP position correction step and an IMU-driven EKF.

\paragraph{PnP position correction}
For each image frame, the keypoint detector provides a list of candidate gate detections. For each detection with all four corners visible, the drone position is estimated by solving the PnP problem using \texttt{SOLVEPNP\_ITERATIVE} in OpenCV, following the same procedure as in our prior work~\cite{bosello2026onyourown}. Each solution passes through three sequential validation filters before being accepted.

The reprojection filter computes the mean reprojection error normalized by the gate's apparent size in the image and rejects solutions above a threshold, discarding geometrically inconsistent detections. 

The distance filter matches the estimated gate position against the known track map and accepts the detection only if the closest gate in the map lies within a maximum range. 

The angle filter checks that the angular difference between the PnP-estimated gate orientation and the map orientation is below a threshold, accounting for the $180^\circ$ rotational ambiguity of symmetric gates.

Among all detections that pass the three filters, only the positional component of the solution corresponding to the closest gate is forwarded to the EKF update step. Since detections that fail the filters are discarded, PnP measurements reached the EKF at approximately 35\,Hz on average during the race.  The measurement covariance is estimated online via a lightweight Monte Carlo procedure: the PnP problem is solved on a set of randomly perturbed copies of the detected corners, sampled from a zero-mean Gaussian distribution with a fixed standard deviation in pixels, and the empirical covariance of the resulting position estimates is computed. This covariance is then rotated into the world frame and scaled by a fixed factor to obtain the final measurement noise matrix passed to the EKF update step. 

\paragraph{IMU-driven EKF}
Gate-corrected position measurements are fused in an EKF with the IMU data streamed by the flight controller at 500\,Hz. The filter propagates at the IMU rate and publishes the state estimate at approximately 165\,Hz. Its state vector is:
\begin{equation}
    \mathbf{x} = \begin{bmatrix} \mathbf{q}^\top,\ \mathbf{p}^\top,\ \mathbf{v}^\top,\ \mathbf{b}_\omega^\top,\ \mathbf{b}_a^\top,\ \delta t \end{bmatrix}^\top \in \mathbb{R}^{17}
\end{equation}
where $\mathbf{q}$ is the orientation quaternion, $\mathbf{p}$ is the position, $\mathbf{v}$ is the linear velocity, $\mathbf{b}_\omega$ and $\mathbf{b}_a$ are the gyroscope and accelerometer biases, and $\delta t$ is a time offset between the IMU and the camera clocks estimated online as part of the state. The propagation step integrates IMU measurements using a first-order linearization of the error-state dynamics. The update step fuses position measurements from the PnP stage, evaluated at the time-offset-corrected measurement time.

On startup, the filter runs a 2-second stationary calibration phase, averaging incoming gyroscope and accelerometer readings to initialize the bias estimates. Propagation begins once the gyroscope magnitude exceeds a motion threshold. In practice, a damaged or misconfigured flight controller can produce spurious gyroscope noise that falsely triggers motion onset while the drone is still on the ground, causing the state to diverge before takeoff. Checking flight controller health before each run is therefore a mandatory pre-flight step.

\begin{figure}
    \centering
    \resizebox{\linewidth}{!}{\includegraphics{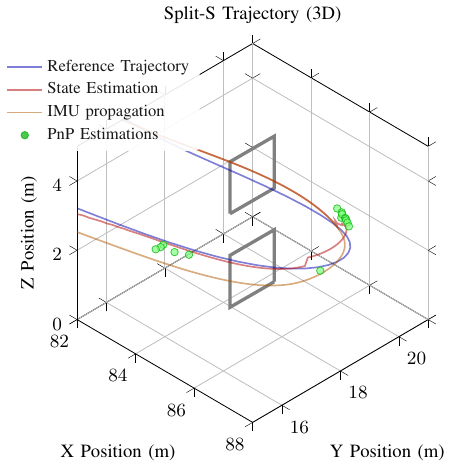}}
    \caption{
    State estimation during the Split-S maneuver through the double gate DG2. The plot compares the reference trajectory, the EKF estimate, the IMU-only propagation from the same initial state, and the accepted PnP position measurements. The IMU-only trajectory is obtained by propagating the recorded IMU measurements without PnP updates. The data were recorded at the venue during the race days and reprocessed offline.
    }
    \label{fig:splitS_detections}
\end{figure}

Fig.~\ref{fig:splitS_detections} shows the estimator during the Split-S, the most demanding maneuver of the track, flown at up to 19.5\,m/s. PnP measurements are available before and after the inversion, while during it the filter relies on IMU propagation alone. The PnP updates keep the estimate close to the reference trajectory, whereas pure IMU propagation from the same initial state drifts by about 2.9\,m within the 4.2\,s window shown.

\paragraph{Extrinsic calibration}
The PnP solver requires an accurate rigid-body transformation between the camera optical frame and the drone body frame. To calibrate this, a printed image of a gate of known dimensions was mounted on a flat wall. The drone was placed on a level podium at a known distance and the state estimator was run in autocalibrate mode with a single-gate track configuration, computing the camera rotation relative to the body frame under the assumption that the drone was level. The resulting extrinsic parameters were kept fixed during flight, and the procedure was repeated for each drone at the beginning of every session, as crashes, repairs, and mount changes altered the camera orientation (Sec.~\ref{sec:lessons}). The autocalibrate procedure can in principle be run directly on the track before flying, but in practice the printed gate setup produced substantially more reliable detections and was used instead.

\paragraph{IMU calibration}
Gyroscope and accelerometer calibrations are performed manually immediately before launching the flight software, using dedicated stick combinations on the radio transmitter. Both calibrations are performed with the drone stationary on a flat surface, ensuring that the bias estimates are valid for the conditions at takeoff.

\subsection{Planning}
\label{sec:planning}

\begin{figure}
        \centering
        \resizebox{\linewidth}{!}{\includegraphics{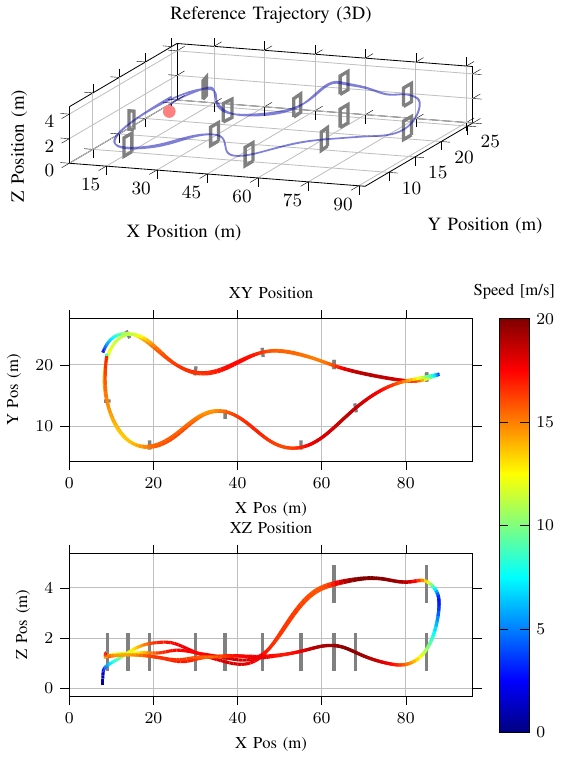}}
        \caption{Time-optimal reference trajectory for the race track (two laps), with gates shown in gray: 3D view, top (XY) and side (XZ) views, and reference speed.}
        \label{fig:track}
    \end{figure}

Trajectories are generated offline using an extended version of the time-optimal planner from~\cite{bosello2026onyourown}. The planner solves a nonlinear program with IPOPT to find a minimum-time trajectory through a sequence of gate waypoints, subject to full rigid-body drone dynamics and actuator constraints. An example trajectory is shown in Fig.~\ref{fig:track}.

The extension adds a perception-aware cost term to the objective, which was absent before. The full cost function is:
\begin{equation}
J = J_{\text{time}} + J_{\text{att}} + J_{\text{rates}} + J_{\text{cam}}
\end{equation}
\begin{equation*}
\begin{aligned}
J_{\text{time}}  &= T \\
J_{\text{att}}   &= \alpha_z \sum_{k=1}^{N}
\left[\min(0,\, e_{z,k}^{(3)})\right]^2 \\
J_{\text{rates}} &= \sum_{k=1}^{N} \Big(
\alpha_{\text{roll}} |\omega_{\text{roll},k}|
+ \alpha_{\text{pitch}} |\omega_{\text{pitch},k}|
+ \alpha_{\text{yaw}} |\omega_{\text{yaw},k}|
\Big) \\
J_{\text{cam}}   &= \alpha_{\text{cam}} \sum_{k=1}^{N}
\left(1 - \mathbf{d}_{k}^{\top}\mathbf{r}_k\right)
\end{aligned}
\end{equation*}
\begin{equation*}
\begin{aligned}
\mathbf{d}_{k} &= R(q_k \otimes q_c)\,\hat{x}, \quad
\mathbf{r}_k = \frac{p_{\text{ref},k} - p_k}{\|p_{\text{ref},k} - p_k\|} \\
p_{\text{ref},k} &= \alpha_k\, p_i + (1-\alpha_k)\, p_{i+1}, \quad
\alpha_k = \min\!\left(1,\; \frac{\|p_i - p_k\|}{d_{\text{smooth}}}\right)
\end{aligned}
\end{equation*}

$J_\text{time}$ minimizes the total flight time, which is the primary objective. $J_\text{cam}$ penalizes misalignment between the camera viewing direction $\mathbf{d}_k$ and the direction to the next gate $\mathbf{r}_k$, promoting gate visibility and reducing PnP reprojection error by keeping gates near the image center. The reference direction interpolates smoothly from the current to the next waypoint over a distance $d_\text{smooth}$, avoiding abrupt heading changes at gate transitions. $J_\text{att}$ penalizes trajectories in which the drone's body z-axis has a negative vertical component, discouraging inverted or near-inverted attitudes that the controller handles poorly. $J_\text{rates}$ penalizes body rates, reducing oscillatory motion that degrades state estimation. In our configuration, the pitch and yaw weights were set to $0$, so that only the roll rate was penalized, as it had the largest impact.

The symbol definitions are as follows: $T$ is total flight time; $N$ is the number of discretization nodes; $q_k$ is the body attitude quaternion at node $k$; $q_c$ is the fixed body-to-camera quaternion; $\mathbf{d}_k$ is the camera viewing direction in the world frame; $p_k$ is the drone position at node $k$; $p_i$ and $p_{i+1}$ are the current and next waypoint positions; $e_{z,k}^{(3)}$ is the vertical component of the body z-axis in the world frame; $\omega_{\text{roll},k}$ is the roll rate at node $k$; and $\alpha_{\text{cam}}$, $\alpha_z$, $\alpha_{\text{roll}}$, $\alpha_{\text{pitch}}$, $\alpha_{\text{yaw}}$ are the respective cost weights.

\subsection{Control}
\label{sec:control}

The high-level controller follows the same MPC formulation as~\cite{bosello2026onyourown}. At each control step, the MPC receives the current drone state from the state estimator and the precomputed reference trajectory from the planner (Sec.~\ref{sec:planning}), and outputs Collective Thrust and Body Rate (CTBR) setpoints. The MPC runs at the same frequency as the state estimator output.

Before transmission to the flight controller, the collective thrust command is converted to a motor PWM value through a nonlinear ESC-aware model. The ESC response is modeled as a first-order system in which rotor speed $\omega$ converges toward a commanded speed $\omega_\text{cmd}$ with time constant $\tau$:
\begin{equation}
    \dot{\omega} = \frac{\omega_{\text{cmd}}(u) - \omega}{\tau}
\end{equation}
The commanded speed is a nonlinear function of the normalized PWM input $u \in [0, 1]$:
\begin{equation}
    \omega_{\text{cmd}}(u) = (\omega_{\max} - \omega_{\min})\sqrt{k\,u^2 + (1-k)\,u} + \omega_{\min}
\end{equation}
where $\omega_\text{min}$ and $\omega_\text{max}$ are the minimum and maximum rotor speeds, and $k$ captures the nonlinearity of the ESC response curve. Inverting this model at steady state yields the PWM command that achieves the rotor speed corresponding to a thrust setpoint. The parameters $\omega_\text{min}$, $\omega_\text{max}$, $k$, and $\tau$ are identified from thrust-pump flights by fitting the model to logged RPM data via nonlinear least squares.

The body rate commands are tracked by the Betaflight PID controller. PID tuning and further flight controller optimizations are described in Secs.~\ref{sec:bfoptim} and~\ref{sec:bfpid}.

\section{Results}
\label{sec:results}

\begin{figure*}
    \centering
    \includegraphics[width=0.95\textwidth]{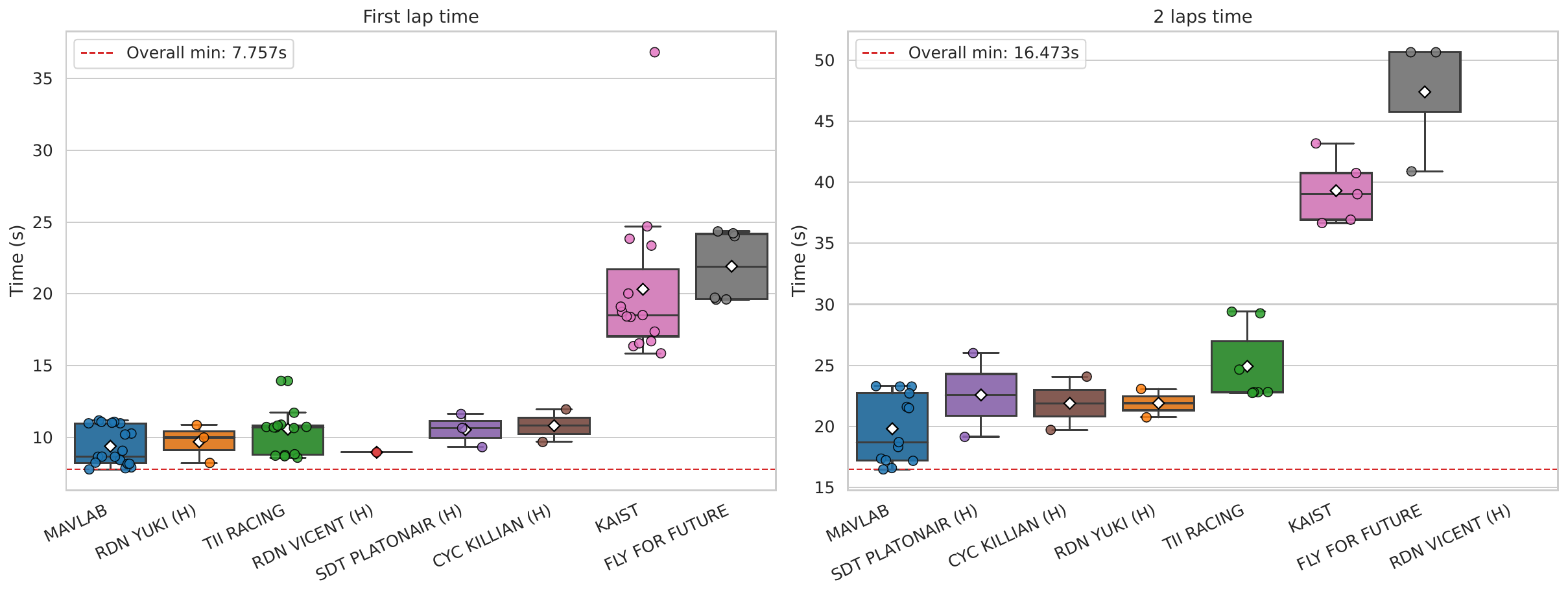}
    \caption{Distribution of first-lap times (left) and two-lap times (right) on the main track for the AI finalists and the human pilots (H), from the official timing data. Boxes show the interquartile range and median, diamonds the mean, and dots individual runs. The dashed line marks the overall best time.}
    \label{fig:race_results}
\end{figure*}

We report results across all four championship categories. Final rankings in the four categories are summarized in Table~\ref{tab:rankings}, and lap-level performance on the shared track is reported in Table~\ref{tab:lap_results}.

\begin{table}[h]
\centering
\caption{Final rankings of the four Grand Challenge finalists. The AI vs.\ Human ranking includes the four human pilots; ``R1'' denotes elimination in the first round.}
\label{tab:rankings}
\begin{tabular}{lcccc}
\toprule
Team & \makecell{Grand\\Challenge} & \makecell{AI vs.\\Human} & \makecell{Multi-\\Drone} & \makecell{Drag\\Race} \\
\midrule
MAVLab         & 1 & 1 & 3 & 1 \\
TII Racing     & 2 & 5 & 1 & R1 \\
KAIST          & 3 & 7 & 2 & 2 \\
Fly for Future & 4 & 6 & 4 & 3 \\
\bottomrule
\end{tabular}
\end{table}

\begin{table}[h]
\centering
\small
\setlength{\tabcolsep}{3.2pt}
\caption{Performance on the shared track (gate layout in Table~\ref{tab:gate_positions}), covering the Grand Challenge and the AI vs.\ Human tournament. Names in bold refer to AI teams, while the others refer to human pilots. Results are ordered by fastest lap. Best time is the two-lap total, measured from G1 in the first lap to G8 in the second lap. Speeds of the other AI teams, and MAVLab's best time (measured with onboard timing), are taken from their publications; ours are computed from the onboard state estimate, with the average speed given by the path length (342\,m) over the two-lap time. A dash indicates data not available or no complete lap recorded.}
\label{tab:lap_results}
\begin{tabular}{lcccc}
\toprule
Team & 
\begin{tabular}{@{}c@{}}Fastest\\lap (s)\end{tabular} &
\begin{tabular}{@{}c@{}}Best\\time (s)\end{tabular} &
\begin{tabular}{@{}c@{}}Top\\speed (m/s)\end{tabular} &
\begin{tabular}{@{}c@{}}Avg.\\speed (m/s)\end{tabular} \\
\midrule
\textbf{MAVLab}         & 7.76  & 16.56       & 28.23       & 20.02       \\
Yuki                    & 8.21  & 20.74       & \textemdash & \textemdash \\
\textbf{TII Racing}     & 8.57  & 22.74       & 25.42       & 15.0 \\
Vicent                  & 8.95  & \textemdash & \textemdash & \textemdash \\
Platonair               & 9.31  & 19.14       & \textemdash & \textemdash \\
Killian                 & 9.67  & 19.71       & \textemdash & \textemdash \\
\textbf{KAIST}          & 15.85 & 36.66       & 12.00       & 9.54        \\
\textbf{Fly for Future} & 19.59 & 40.71       & 12.50       & \textemdash \\
\bottomrule
\end{tabular}
\end{table}

\subsection{Grand Challenge and AI vs.\ Human}

Table~\ref{tab:lap_results} reports the best results recorded by each participant, including the human pilots, on the main track (Table~\ref{tab:gate_positions}), with a more detailed overview in Fig.~\ref{fig:race_results}. The AI teams set their best lap and two-lap times during the Grand Challenge time trials, except for MAVLab, whose best run (16.56\,s) was flown in the AI vs.\ Human semifinal~\cite{bahnam2025monorace}.

Of the 14 quarterfinalists, eight completed all 22 gates in the Quarterfinals or Semifinals, while the remaining six passed at most four gates. In the Final, MAVLab completed the race in 17.23\,s, followed by TII Racing (22.80\,s), KAIST (36.66\,s), and Fly for Future (56.66\,s). TII Racing's best official time (22.74\,s) was set in the Semifinal.

MAVLab posted the fastest lap and the fastest two-lap run overall, ahead of all human pilots. TII Racing achieved the second-fastest AI lap, competitive with the top human pilots on raw pace, but did not complete a full two-lap run with its fastest setup. That trajectory, designed for a top speed of 24\,m/s, completed single laps in about 8.7\,s but never two consecutive laps; we therefore raced with a more conservative 19\,m/s trajectory, which completed both laps consistently in about 23\,s (Sec.~\ref{sec:lessons}).

In the AI vs.\ Human tournament, MAVLab was the only autonomous drone to win a match: it beat Vicent in the quarterfinals, Killian in the semifinals, and Yuki in the final. The other three AI finalists were eliminated in the quarterfinals without completing the race; in our match, the human-piloted drone collided with ours during the Split-S.

Among the human pilots, pace was closely matched at the top. Notably, all pilots competed on a drone they were not used to: the piloted drones were built to replicate the weight, weight distribution, and external geometry of the autonomous platform, with dummy components replacing the onboard computer and camera. This unfamiliar handling likely affected performance and contributed to crashes during the event. 

\subsection{Multi-Drone Race}
TII Racing won the Gold Multi-Drone Race in 22.81\,s, followed by KAIST (36.94\,s); MAVLab crashed after 15 gates and Fly for Future after 5 gates. We flew the same 19\,m/s trajectory used in the Grand Challenge, regenerated from our assigned starting podium. In the head-to-head and multi-drone formats, the AI teams faced additional challenges not present in the time trials. Flying alongside other drones introduces aerodynamic disturbances, the risk of physical collisions, and perceptual degradation: bright LEDs from competing drones and gates partially occluded by other vehicles in the image can both degrade gate detection reliability. During a multi-drone practice session, one of our drones was knocked out by a collision with another team's drone.

\subsection{Drag Race}
Since the gates had to be moved to set up the different track layout, the Drag Race took place in the last slot of the last day. MAVLab won (4.43\,s), followed by KAIST (7.90\,s) and Fly for Future (13.51\,s). TII Racing was eliminated in the first round against KAIST: a bug in the MPC saturated all the commands at takeoff and the drone flipped on the start podium.

\subsection{Lessons Learned}
\label{sec:lessons}
For most teams, this was their first deployment outside a controlled lab environment, and the stacks were not yet hardened against these conditions. Our team logged about 190 runs over the twelve days at the venue, about 70 of which completed both laps. The first two-lap flight came only on the third day, after retraining the keypoint detector on images collected at the venue, recalibrating the camera extrinsics, and retuning the MPC weights.

\paragraph{Reliability over speed}
We maintained a set of reference trajectories with increasing top speed (14.5, 17.5, 19, and 24\,m/s), each paired with a camera mount angle that keeps the gates in view at the corresponding body pitch, and assigned each drone to one configuration. The two-lap times were about 29.4\,s, 24.6\,s, and 23\,s for the first three, while the 24\,m/s trajectory never completed two laps. Choosing the 19\,m/s configuration for the competition runs cost about 5.5\,s with respect to MAVLab in the Grand Challenge, but it was decisive in the Multi-Drone Race, where completing the race was enough to win.

\paragraph{Hardware degradation}
Crashes were frequent and their effects accumulated. Bent frames prevented the drones from sitting flat on the podium, corrupting the initial attitude assumed by the state estimator; loosened flight controller nuts produced IMU spikes that made the EKF drift before takeoff; motors broke, and a battery detached during the Split-S. Each repair or mount change altered the camera extrinsics, so we re-estimated them per drone at the beginning of every session. Across drones, the calibrated camera pitch ranged from $23^\circ$ to $43^\circ$ and differed from the nominal mount angles (Sec.~\ref{sec:platform}) by several degrees, depending on the build quality of each drone and of its 3D-printed mount.

\paragraph{Operations}
Several failed runs were caused by operations rather than by the autonomy stack: Wi-Fi interference caused the ground station to send repeated trajectory commands, processes left running from a previous launch crashed the drone at takeoff, and a software bug cost us the Drag Race. A fixed pre-flight procedure, covering flight controller health, calibration, and launch checks, proved as important as algorithmic improvements.

\section{Conclusions}
\label{sec:conclusions}

We presented our system for the A2RL~$\times$~DCL 2025 competition, where we achieved first place in the Multi-Drone Race and second place in the Grand Challenge. This first edition required teams to solve full system integration and iterate quickly under a constrained setup based on a monocular camera, an IMU, and fully onboard computation.

Our main observation is that performance was not limited by control alone. While an RL-based approach achieved the top results, state estimation and overall system reliability were the main factors affecting performance. Classical, model-based methods remained competitive when combined with accurate estimation and careful integration.

The field campaign also showed that consistency across repeated runs, rather than peak speed, decided most events. Our fastest configuration matched the lap pace of the top human pilots but never completed two laps, while a more conservative configuration completed the race reliably, which secured second place in the Grand Challenge and the win in the Multi-Drone Race. Closing this gap requires a state estimator that remains accurate at higher speeds and a hardware and software setup that tolerates the wear and repairs of a competition.

\section*{Acknowledgments}
The authors thank ASPIRE, A2RL, and DCL for organizing the competition and for their support throughout the event.

\bibliographystyle{IEEEtran}
\bibliography{./IEEEtranBST/IEEEabrv,biblio}

\end{document}